\documentclass[11pt]{article}

\usepackage[final]{acl}

\usepackage{times}
\usepackage{latexsym}
\usepackage[T1]{fontenc}
\usepackage[utf8]{inputenc}
\usepackage{microtype}
\usepackage{inconsolata}

\usepackage{amsmath,amssymb}
\allowdisplaybreaks

\usepackage{graphicx}
\usepackage{booktabs}
\usepackage{array}
\usepackage{tabularx}

\usepackage{url}

\newcommand{\tablesize}{%
    \fontsize{8pt}{9.5pt}\selectfont
}

\newcommand{\tableformat}{%
    \tablesize
    \renewcommand{\arraystretch}{1.15}%
    \setlength{\tabcolsep}{4pt}%
}

\title{PaRe: Pareto Frontier Snapshot-Based Resampling for Efficient Agent RL}

\author{\begin{tabular}{c}
\bfseries
Xi Chen\quad Shuai Yang\quad Renxi Liu\quad Chen Tang\quad Zhaomou Song\\
Xian Wang\quad Xing Li\quad Xiaoguang Li\quad Weizhe Lin\textsuperscript{*}\quad Yaoyuan Wang\\
\normalfont Huawei Technologies Co., Ltd.\\
\normalfont \textsuperscript{*}Corresponding author: \texttt{linweizhe1@huawei.com}
\end{tabular}}

\begin{document}
\maketitle

\begin{abstract}
Agent reinforcement learning (RL) for long-horizon, multi-turn tool-using agents incurs substantial inference and tool-execution costs. However, not all intermediate steps are equally consequential to the quality of the final trajectory. Uniformly allocating rollout computation across entire trajectories can therefore spend substantial resources on steps that provide limited opportunities for improving agent capabilities. We present PaRe, a criterion-entropy-weighted snapshot resampling method that identifies frontier states near the model's capability boundary and directs further reasoning and training toward them. PaRe identifies promising resampling points using entropy-weighted criterion residuals and resumes exploration from the selected workspace snapshots. Experiments on ClawGym with the Qwen3-4B agent demonstrate that PaRe achieves higher Average@3 and Best-of-3 scores than GRPO after 100 training steps. Relative to GRPO, PaRe reduces wall-clock time by 8.3\% and training tokens by 12.5\%.
\end{abstract}

\section{Introduction}

Long-horizon, tool-using agents solve tasks through repeated reasoning and interaction with external environments, including file manipulation, command execution, and workspace inspection. Frameworks such as ReAct establish this interaction paradigm, while environments such as ClawGym and WebArena support evaluation on realistic tool-use tasks \citep{yao2023react,bai2026clawgym,zhou2024webarena}. As task horizons grow, rollout computation is increasingly spent on routine interactions and repeatedly executing prefixes that have already reached similar workspace states.

Recent RL methods improve language-model reasoning through outcome-based optimization and group-relative updates \citep{shao2024deepseekmath,yu2025dapo}. Agent-specific methods further explore turn-level optimization and tool-integrated training for multi-turn interactions \citep{dong2026arpo,ding2026gtpo}. However, trajectory-level updates assign a shared advantage to generated tokens within a trajectory, despite substantial differences in the information and task progress contributed by individual turns. Meanwhile, tree-based rollout methods explore structured sampling and prefix sharing to allocate computation across intermediate states \citep{he2026bpo,ji2026treegrpo,zhang2026igrpo,zou2026trace,li2026patr}. AgentCollab instead focuses on inference-time collaboration through self-evaluation across models with different reasoning capacities \citep{gao2026agentcollab}. Unlike these approaches, we investigate how to allocate RL rollout computation by identifying promising points near the model's capability frontier and resampling before trajectories substantially diverge.

We propose PaRe, a criterion-entropy-weighted snapshot resampling method for multi-turn agent RL. PaRe identifies promising intermediate states near the model's capability frontier and redirects rollout computation toward exploring alternative continuations from these states. By reusing existing workspace states and optimizing only newly generated suffixes, PaRe reduces redundant interactions while focusing training on potentially informative trajectory segments.

\section{Background}

\paragraph{Multi-turn workspace agents.}
A workspace agent interacts with an environment through a sequence of tool calls. Let a trajectory for task $x$ be $\tau=(o_1,a_1,\ldots,o_T,a_T)$, where observations and actions may update a persistent workspace $w_t$. A snapshot $s_t$ records the workspace state after turn $t$. Restoring $s_t$ reuses the effects of preceding interactions without replaying the prefix. A fresh agent session resumes from the restored workspace, with the original prefix provided as context for generating the subsequent suffix.

\paragraph{Group-relative policy optimization.}
For each task, group-relative methods estimate advantages by comparing the rewards of multiple sampled trajectories. Group Relative Policy Optimization (GRPO) uses group-level reward statistics to normalize outcome rewards for policy optimization \citep{shao2024deepseekmath}. In a simplified form,
\begin{equation}
 A_i = \frac{R_i-\operatorname{mean}(R_1,\ldots,R_G)}
 {\operatorname{std}(R_1,\ldots,R_G)+\epsilon},
 \label{eq:grpo}
\end{equation}
where $R_i$ is the outcome reward of trajectory $i$ and $G$ is the group size. The resulting advantage is used to optimize the generated policy tokens. 

\section{PaRe}

\subsection{Overview}

PaRe operates on groups of trajectories sampled for the same task. During an initial full rollout, the agent records workspace snapshots and criterion-level progress scores at each turn across all trajectories in the group. Terminal criterion scores from the group are used to estimate criterion entropy. PaRe combines criterion entropy with the discrepancies between intermediate criterion scores and their corresponding terminal scores, and selects a single snapshot from the entire group for resampling.

\begin{figure*}[t]
    \centering
    \includegraphics[width=\textwidth]{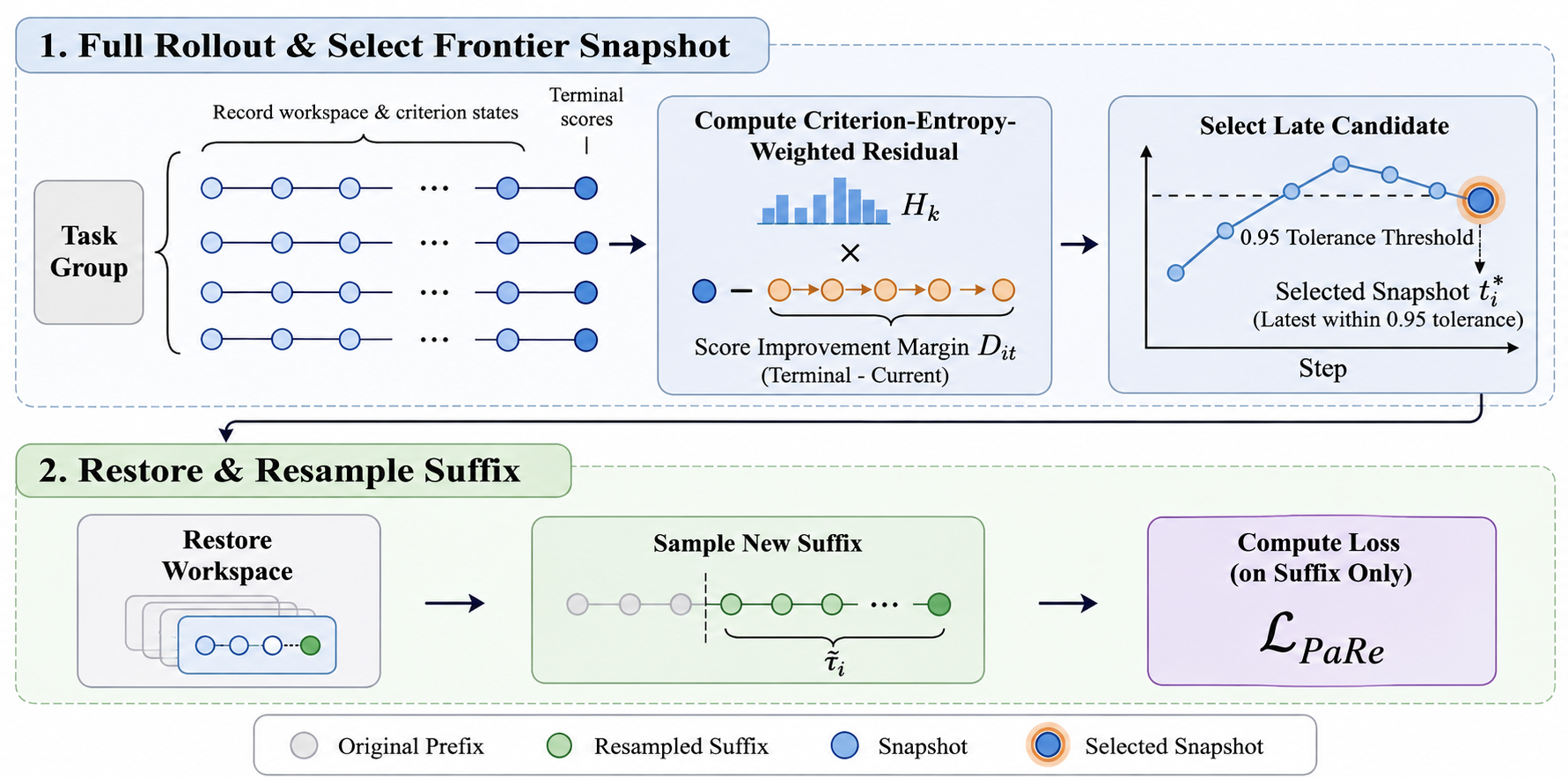}
    \caption{PaRe method overview. We record intermediate workspace snapshots during initial full rollouts, score all snapshots using criterion-entropy-weighted residuals, select a single frontier snapshot, restore its workspace, and resample a new suffix for suffix-only optimization. The reused prefix tokens are masked out from the policy loss.}
    \label{fig:pare_overview}
\end{figure*}

\subsection{Criterion-Entropy-Weighted Residual}

Suppose a task has $K$ evaluation criteria. Let $r_{ik}\in[0,1]$ be the terminal score of criterion $k$ for trajectory $i$, and let $c_{itk}\in[0,1]$ denote the corresponding criterion progress score recorded at snapshot turn $t$. We estimate the criterion entropy from the empirical distribution of terminal scores across trajectories in the same task group. After discretizing scores into $B$ bins, let $p_{kb}$ be the fraction of trajectories whose score for criterion $k$ falls in bin $b$. The normalized empirical entropy is
\begin{equation}
    H_k=-\frac{1}{\log B}\sum_{b=1}^{B}p_{kb}\log(p_{kb}+\epsilon).
    \label{eq:entropy}
\end{equation}
A higher $H_k$ indicates greater variation in the group's terminal outcomes for criterion $k$. Criterion entropy measures differences in terminal outcomes across trajectories. PaRe combines criterion entropy with intermediate criterion residuals to identify promising resampling points where further exploration may be useful.

The criterion residual at snapshot $s_{it}$ is
\begin{equation}
    d_{itk}=|r_{ik}-c_{itk}|,
    \qquad
    D_{it}=\sum_{k=1}^{K}H_kd_{itk}.
    \label{eq:residual}
\end{equation}
Thus, discrepancies on criteria with more variable terminal outcomes contribute more to the snapshot score. Let $\mathcal{S}$ denote the set of all snapshots collected across the initial trajectories in the task group. The maximum weighted residual across the group is
\begin{equation}
    D^{\max}=\max_{s_{it}\in\mathcal{S}}D_{it}.
\end{equation}
Given a threshold $\rho$, PaRe forms the candidate set
\begin{equation}
    \mathcal{C}
    =
    \left\{
    s_{it}\in\mathcal{S}
    \mid
    D_{it}\geq \rho D^{\max}
    \right\}
\end{equation}
and selects the latest candidate snapshot:
\begin{equation}
    s^\star
    =
    \arg\max_{s_{it}\in\mathcal{C}}t,
    \qquad
    \rho=0.95.
    \label{eq:selection}
\end{equation}
This selection rule favors snapshots that are late in the trajectory while maintaining a high entropy-weighted criterion residual. We refer to the selected state as a frontier snapshot. Its entropy-weighted residual identifies a promising resampling point near the model's capability boundary, where subsequent exploration can focus on alternative continuations.

\subsection{Suffix Resampling and Loss Masking}

After selecting the single snapshot $s^\star$, PaRe restores its corresponding workspace and initializes a fresh agent session. The original prefix associated with the selected snapshot is retained as context, and the agent samples a new suffix
\begin{equation}
    \tilde{\tau}_i
    =
    (o_{t^\star+1},a_{t^\star+1},
    \ldots,o_{\tilde{T}},a_{\tilde{T}})
\end{equation}
conditioned on the prefix and the restored workspace. The newly sampled suffix receives a terminal task reward. Group-relative advantages are computed from the newly sampled suffix outcomes for the task group. Specifically, eight independent suffixes are sampled from the selected snapshot to form the group for advantage computation. Only tokens generated in the new suffix enter the policy objective:

\begin{align}
\mathcal{L}_{\text{PaRe}}
= -\mathbb{E}_{i}\Bigg[
&\sum_{t\in\tilde{\tau}_i}
\min\Big(
\omega_{it}(\theta)A_i, \notag\\
&\qquad\bar{\omega}_{it}(\theta)A_i
\Big)
\Bigg]
\label{eq:loss}
\end{align}
where
\begin{equation}
    \bar{\omega}_{it}(\theta)
    =   
    \operatorname{clip}
    \left(
    \omega_{it}(\theta),
    1-\eta,
    1+\eta
    \right).
\end{equation}
Here, $\omega_{it}(\theta)$ is the policy probability ratio, $\bar{\omega}_{it}(\theta)$ is its clipped version, and $\eta$ is the clipping parameter. Tokens belonging to the reused prefix are masked out from the policy loss, as shown in Figure~\ref{fig:pare_overview}. 

\section{Experiments}

\subsection{Setup}

We evaluate PaRe on ClawGym using Qwen3-4B-Instruct-2507 initialized with the lightweight ClawGym-Light-4B SFT checkpoint. Training runs for 100 optimization steps. Each step processes eight task groups with eight trajectories per group. The paired schedule alternates a full-rollout step and a snapshot-resampling step on the same batch of eight tasks; across 50 pairs, this covers 400 task instances and 6,400 trajectories. If a selected snapshot is unavailable or all of its recorded intermediate criterion progress scores are zero, the procedure falls back to the initial workspace. The GRPO baseline uses full rollouts for 2 epochs to achieve the same overall rollout count.

We evaluate on 200 ClawGym-Bench tasks. Each checkpoint is evaluated with three independent rollouts per task at temperature 0.7. A rollout exceeding 900 seconds receives reward zero; other infrastructure failures are retried up to three times. 

\subsection{Effect of Lightweight SFT}

Table~\ref{tab:sft} reports the initial checkpoint results. Lightweight SFT improves both evaluation metrics over the base instruction checkpoint, providing the starting point for the RL experiments.

\begin{table}[t]
\centering
\small
\begin{tabular}{lcc}
\toprule
Checkpoint & Average@3 & Best-of-3 \\
\midrule
Qwen3-4B-Instruct-2507 & 0.267 & 0.344 \\
ClawGym-Light-4B & 0.285 & 0.416 \\
\bottomrule
\end{tabular}
\caption{Evaluation before RL training.}
\label{tab:sft}
\end{table}

\subsection{Main Results}

Table~\ref{tab:main} compares PaRe with the SFT initialization and full-rollout GRPO. After 100 optimization steps, PaRe obtains 0.313 Average@3 and 0.427 Best-of-3, improving over GRPO by 0.011 and 0.009, respectively. These results indicate that snapshot resampling can improve task performance while reducing the amount of regenerated content.

\begin{table}[t]
\centering
\small
\begin{tabular}{lcc}
\toprule
Method & Average@3 & Best-of-3 \\
\midrule
ClawGym-Light-4B & 0.285 & 0.416 \\
GRPO-100 & 0.302 & 0.418 \\
PaRe-100 & \textbf{0.313} & \textbf{0.427} \\
\bottomrule
\end{tabular}
\caption{Main results on ClawGym-Bench tasks.}
\label{tab:main}
\end{table}

\subsection{Rollout Cost}

We compare the cost of full-rollout and snapshot-resampling training steps. Compared with GRPO, PaRe reduces average wall-clock time by 8.3\% and the number of submitted tokens by 12.5\%. The reduction comes from continuing from restored workspace states rather than regenerating the complete interaction prefix. 

\subsection{Snapshot-Selection Diagnostics}

We conduct two complementary comparisons to examine the snapshot-selection rule.

\paragraph{Inference diagnostic.}
Using the SFT checkpoint without further training, we evaluate four conditions on rollout tasks. Full starts from an empty workspace. PaRe Frontier restores the entropy-weighted frontier snapshot from the corresponding full trajectory. Random uniformly samples a historical snapshot from full trajectory, while TokEnt selects the turn with the highest token entropy. As shown in Table~\ref{tab:diagnostic}, among the snapshot-selection methods, PaRe Frontier achieves the highest reward and criterion entropy, while also reducing inference time. Random and TokEnt reduce time but do not match the PaRe reward and criterion entropy in this diagnostic. In particular, token-level uncertainty does not necessarily identify workspace states with high unresolved task-criterion discrepancy. 

\begin{table}[t]
\centering
\small
\begin{tabular}{lccc}
\toprule
Condition & Reward & Crit. Ent. & Rollout Time (\%) \\
\midrule
Full          & 0.443 & \textbf{0.226} & -- \\
Random        & 0.498 & 0.118 & -18.4 \\
TokEnt        & 0.440 & 0.160 & -16.7 \\
PaRe & \textbf{0.522} & 0.201 & \textbf{-18.8} \\
\bottomrule
\end{tabular}
\caption{Inference snapshot diagnostic on rollout tasks. Time reports the mean
relative change in execution time compared with Full; PaRe Frontier also has the
largest median reduction (20.9\%).}
\label{tab:diagnostic}
\end{table}


\paragraph{RL training comparison.}
We further compare previous snapshot-selection strategies for RL training. As shown in Table~\ref{tab:selection_rl}, Random selection \citep{ji2026treegrpo} obtains lower scores than the SFT initialization, while TokEnt \citep{he2026bpo} remains slightly below full-rollout GRPO. Although Random achieves a relatively high reward in the inference diagnostic, this appears to result from occasionally selecting a snapshot from which a high-reward completion is relatively easy to obtain; the subsequent suffixes show limited divergence and therefore provide a weak training signal. PaRe-100 achieves the best results among these methods. This comparison suggests that selecting arbitrary historical snapshots or selecting solely by token entropy is insufficient for preserving the training benefit of full rollouts in this setting.

\begin{table}[t]
\centering
\small
\begin{tabular}{lcc}
\toprule
Method & Average@3 & Best-of-3 \\
\midrule
GRPO-100 & 0.302 & 0.418 \\
Random-100 & 0.274 & 0.403 \\
TokEnt-100 & 0.298 & 0.413 \\
PaRe-100 & \textbf{0.313} & \textbf{0.427} \\
\bottomrule
\end{tabular}
\caption{RL training comparison of snapshot-selection strategies.}
\label{tab:selection_rl}
\end{table}

\section{Related Work}

\paragraph{RL objectives for multi-turn agents.}
DeepSeekMath and DAPO establish group-relative, outcome-based optimization for language-model RL \citep{shao2024deepseekmath,yu2025dapo}. Recent agent-oriented methods, including ARPO and GTPO, explore policy optimization for tool use and turn-level interactions \citep{dong2026arpo,ding2026gtpo}. AgentCollab instead focuses on inference-time model collaboration \citep{gao2026agentcollab}. PaRe complements these approaches by changing rollout data collection through workspace snapshot resampling and suffix-only optimization.

\paragraph{Tree-structured rollout and branching.}
Recent methods such as Tree-GRPO, IGRPO, TRACE, BPO, PATR, and SPARK explore shared-prefix sampling, state-level branching, and adaptive rollout allocation \citep{ji2026treegrpo,zhang2026igrpo,zou2026trace,he2026bpo,li2026patr,wu2026spark}. These methods primarily organize exploration through shared prefixes, branching structures, or adaptive allocation. PaRe instead selects a single snapshot from the initial trajectory group using terminal criterion entropy combined with intermediate criterion residuals. PaRe's distinction lies in its criterion-entropy-weighted selection of the resampling point, rather than constructing a general rollout tree.

\section{Conclusion}

We presented PaRe, a snapshot-based resampling method for multi-turn agent RL. PaRe selects intermediate workspace states using criterion-entropy-weighted residuals. On ClawGym, PaRe improves Average@3 and Best-of-3 over GRPO while reducing execution time and training tokens. The diagnostic and training comparisons further indicate that criterion-aware snapshot selection is more effective than random or token-entropy-based selection.

\section*{Limitations}

This work has two main limitations: First, PaRe relies on task-level criterion evaluation signals for snapshot selection. For tasks without well-defined evaluation criteria or with sparse criterion feedback, how to construct effective measures of outcome differentiation remains an open question. Second, this work primarily uses Workspace Snapshots to restore historical file states. For complex Agent tasks involving changes to external environment states or irreversible interactions, ensuring consistent state restoration and extending the applicability of snapshot-based resampling remain important directions for future work.

\bibliography{pare_refs}

\end{document}